\documentclass[letterpaper]{article}
\usepackage[preprint]{aaai2027}
\usepackage[hyphens]{url}
\usepackage{graphicx}
\usepackage{natbib}
\usepackage{caption}
\usepackage{booktabs}
\usepackage{amsmath}
\title{Right Genes, Wrong Experiment:\\How Much Do LLM Gene Rankings Depend on the Assay?}
\author{Ruoyu Zhang\textsuperscript{\rm 1}, Zhaocen Liu\textsuperscript{\rm 1}, Muyun Dai\textsuperscript{\rm 2}, Huan Zhong\textsuperscript{\rm 1}\corresponding}
\affiliations{\textsuperscript{\rm 1}University of British Columbia\quad \textsuperscript{\rm 2}Monash University}

\begin{document}

\maketitle

\begin{abstract}
Language models can now rank the genes most likely to matter in a CRISPR screen, and their rankings beat chance by a wide margin. It is unclear how much of that score comes from reading the experiment and how much from knowing which genes matter in most experiments. We separate the two with a swap test, which scores a model's answer for one screen against the measured hits of a different screen that studies the same kind of trait under other conditions. Across 30 models and 334 held-out AssayBench screens, the borrowed answer keeps about half of the score. Better models raise this shared floor far less than their own score (3.6-fold versus 8.5-fold across models); most of their advantage comes from a condition-specific part on top of it, which grows steadily with scale. In direct prompt edits on open models of up to 7B parameters, the models react when the whole experiment changes and show no detectable reaction when a single condition, such as the drug or the screen objective, changes. We propose reporting the swap gap next to utility for any AI system that makes predictions for a specific experiment.
\end{abstract}

\section{Introduction}

A biologist who asks which gene knockouts sensitize leukemia cells to drug X wants the genes that matter for drug X. A list of genes that sensitize almost any cell to almost any stress will contain some real hits, but it does not answer that question.

In a CRISPR screen, biologists switch off thousands of genes, one per cell, and measure which of them change a trait of interest, such as whether cells survive a drug. The genes that change it are called hits. Screens are expensive, and a good ranking of likely hits decides which genes get tested, so hit prediction is a direct way for AI to speed up experimental science. AssayBench turns this into a benchmark of 1,920 public CRISPR screens, each described in free text, on which a model reads the description and returns its top 100 genes \citep{debrouwer2026assaybench}. Frontier models score well, with the Gemini family reaching 0.150 on the benchmark's ranking score, where a random list scores zero. Yet a baseline that never reads the description, and simply ranks genes by how often they were hits in past screens of the same kind, comes close to them.

A high score therefore does not show that a model read the experiment. Some genes are hits in many screens. Essential genes, which cells need to survive under almost any condition, are the clearest case, and a list full of them scores well almost everywhere. An AI system that helps plan the next experiment also has to change its answer when the experiment changes. We ask \emph{how much of a model's score comes from the specific experiment it was asked about.}

\begin{figure*}[t]
\centering
\includegraphics[width=\textwidth]{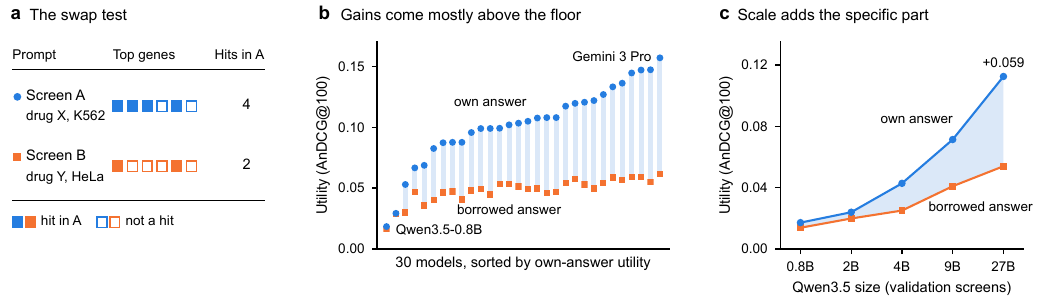}
\caption{\textbf{Borrowed answers keep about half the score.} Scores are AnDCG@100: a random list scores 0, and higher is better. (a) The swap test. A model writes an answer for donor screen B, and we score it against the measured hits of target screen A. Both screens measure cell survival but use a different drug and cell line. (b) The 30 models on 334 test screens, sorted by score. Circle: the model's answer for the target screen itself. Square: its answer for the donor screen, scored on the target. Shaded bar: the difference, which we call the condition-specific part. Circles vary 8.5-fold across models, squares only 3.6-fold. (c) Five sizes of Qwen3.5 on 218 validation screens. The shaded area is the condition-specific part, which grows from 0.003 at 0.8B to 0.059 at 27B.}
\label{fig:swap}
\end{figure*}

Our test (Figure~\ref{fig:swap}a) takes a target screen A and a donor screen B that measures the same kind of trait under other conditions, for example cell survival with a different drug and cell line. We ask the model about B and score its answer against the hits of A. If the model uses the experiment, this borrowed answer should score far below its own answer for A. The score that the borrowed answer keeps is shared across experiments; we call it the \emph{shared floor}. The rest, own score minus borrowed score, is the \emph{condition-specific part}. The test follows counterfactual evaluation of language models \citep{wu2024reasoning,ribeiro2020checklist}. Our contributions are:
\begin{itemize}
\item \textbf{A swap test and a swap gap.} The swap gap is the condition-specific part as a single number that can sit next to any leaderboard score.
\item \textbf{Half the score is shared.} On 30 models and 334 test screens, a borrowed answer keeps about half the score. Better and larger models gain mostly in the condition-specific part.
\item \textbf{Small open models respond to whole experiments only.} Replacing the whole description lowers the score; replacing only the drug, the cell line or the screen objective does not. Once every model ranks the same 100 candidate genes, the whole-description effect also falls below detection.
\end{itemize}

\section{The Swap Test}

\paragraph{Task and models.} Each AssayBench task gives a free-text description of a screen. The description states the screen objective (what the experimenters were looking for), the cell line, the treatment, the perturbation modality (whether genes are switched off, turned down or turned up) and the hit definition (the threshold that makes a gene a hit). Each screen also belongs to a phenotype class, the broad kind of trait it measures, such as cell survival or the level of a protein. The model returns 100 genes, and we score the list with AnDCG@100, which rewards placing true hits near the top and is adjusted so that a random list scores zero \citep{debrouwer2026assaybench}. We call this score utility. We use the predictions that the benchmark released for 30 models from 11 families, so our scores match the published leaderboard. Our main set is the 334 test screens, the most recently published screens in the benchmark, and we repeat the analysis on the 218 validation screens. We verified that our scorer reproduces the official one exactly.

\paragraph{Borrowed answers.} For each target screen A, we pick a donor screen B in the \emph{same phenotype class}. B comes from a different source (the publication that reported the screen) and differs from A in cell line, treatment, screen type or library (the set of genes tested). Among eligible donors we take the one most similar in metadata, which makes B the screen most likely to deserve a similar answer. If even this close donor scores clearly worse, the model is using the conditions that differ. We then score the model's own answer for B against the hits of A. We add two reference points for comparison. A donor from a \emph{different} phenotype class should keep less of the score, because it measures another kind of trait. A single \emph{fixed list} per model shows what the model achieves without reading any question: the 100 genes that rank highest when its answers to training and validation screens are pooled, with top-ranked genes counting more. The fixed list never sees a test screen.

\begin{table}[t]
\centering
\small
\begin{tabular}{lcccc}
\toprule
 & \multicolumn{1}{c}{Own} & \multicolumn{3}{c}{Share of own utility kept} \\
\cmidrule(lr){3-5}
Family & utility & Same class & Other class & Fixed list \\
\midrule
Gemini & 0.150 & 39\% & 20\% & 36\% \\
GPT    & 0.139 & 42\% & 21\% & 37\% \\
Claude & 0.110 & 43\% & 24\% & 45\% \\
Qwen   & 0.078 & 52\% & 27\% & 53\% \\
\bottomrule
\end{tabular}
\caption{Own-answer AnDCG@100 on 334 test screens and the share kept by a borrowed answer from a donor in the same phenotype class, a donor from a different phenotype class, and a fixed per-model list. Family means over member models.}
\label{tab:families}
\end{table}

\paragraph{The swap gap.} For model $m$ and target $A$, the swap gap is
\begin{equation}
\Delta_m(A) = U\big(r_m(A), y_A\big) - U\big(r_m(B), y_A\big),
\end{equation}
where $U$ is utility, $r_m(\cdot)$ is the model's ranking and $y_A$ the measured hits of $A$. A model that ignores the experiment gives the same kind of answer to A and B, so its gap is $\Delta = 0$ however high its utility. A positive gap means the model's own answer fits its screen better than its answer for the donor screen. We summarize by family and compute 95\% intervals with 10,000 bootstrap replicates that resample sources, since screens from one publication are not independent.

\section{Results}

\subsection{Borrowed answers keep half the score}

The retained share is the borrowed answer's score divided by the own answer's score. Table~\ref{tab:families} reports it for the four families that include both frontier and open models. A borrowed answer from a donor in the same phenotype class keeps 39--52\% of a family's own-answer utility. The fixed list, which ignores the question entirely, keeps about the same, 36--53\%. An answer written for a different experiment is thus worth about as much as an answer written for no experiment at all. A donor from a different phenotype class keeps less, 20--27\%, so the kind of trait a screen measures does shape the answers.

Essential genes are hits in almost every survival screen, so survival screens could explain this floor. They do not: after dropping every screen that measures cell survival or growth (290 target screens remain), borrowed answers still keep 39--52\%. The other half of the score does depend on the experiment: the family-median swap gap is 0.072, 95\% CI [0.046, 0.106], so models do use the screen description.

Both findings also hold on other screens. On the validation split, borrowed answers keep 41--46\% and the gap is 0.087 [0.038, 0.114]. On 19 screens published after September 2025, borrowed answers keep 50--61\% of the score for the Claude, GPT and Gemini families. These 19 screens come from five sources, too few for an interval, so we report the shares alone.

\begin{figure}[t]
\centering
\includegraphics[width=\columnwidth]{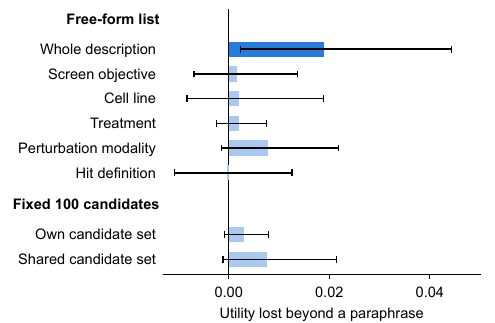}
\caption{\textbf{Effect of editing the screen description.} Each row shows how much the score drops when the screen description is edited, minus the drop caused by simply rewording it; 0 means no effect. Bars show the mean and whiskers the 95\% interval; the dark blue bar marks an interval that excludes 0. Results are pooled over four open models of up to 7B parameters. Replacing the whole description lowers the score by 0.019. Replacing any single condition has no detectable effect, and the whole-description effect also becomes undetectable once the model ranks a fixed set of 100 candidates.}
\label{fig:interventions}
\end{figure}

\subsection{Better models gain mostly above the floor}

Since half of every score is shared, we next ask what separates models. Figure~\ref{fig:swap}b places all 30 models on one plot. Own-answer utility ranges from 0.018 to 0.157, an 8.5-fold spread. Borrowed-answer utility also rises, but only from 0.017 to 0.062. What separates strong models from weak ones is therefore mostly the condition-specific part.

The smallest model shows the extreme case, where the shared part is nearly everything. Qwen3.5-0.8B scores 0.018 with its own answers and 0.023 with its fixed list: for this model, reading the screen description does not beat ignoring it.

As the same model grows, the condition-specific part appears. Across five sizes of the Qwen3.5 model, from 0.8B to 27B parameters (Figure~\ref{fig:swap}c), own-answer utility rises from 0.017 to 0.113 while borrowed-answer utility rises only from 0.014 to 0.054. The swap gap grows nearly eighteenfold, and the retained share falls from 81\% to 48\%. The gap is also stable for each model: when we split the sources into two random halves, the order of models by swap gap on one half matches the order on the other: the median Spearman correlation over 2,000 splits is 0.83, against $-0.01$ with shuffled model labels.

A leaderboard score therefore mixes two quantities, a shared floor that almost every model reaches by knowing which genes matter in most screens, and a condition-specific part that only stronger models earn. Reporting both shows which one a new method improves.

\subsection{Small open models respond to whole experiments only}

To find which part of the description produces the condition-specific part, we need edited descriptions, which the released predictions do not contain. We re-ran four open models (Qwen2.5-1.5B and 7B, Mistral-7B, OLMo-2-7B) on 84 target screens from 52 sources and edited the description directly. Any edit changes the wording as well as the science, and wording alone can change a model's answer. We therefore also run a paraphrase, a rewording that keeps the meaning, and report only the loss beyond it.

Replacing the whole description with that of a donor screen costs 0.019 utility beyond the paraphrase, 95\% CI [0.002, 0.044] (Figure~\ref{fig:interventions}, top). The answers also move: their overlap with the original ranking drops by 0.105 more than under paraphrase [0.055, 0.162].

A whole description changes many conditions at once, so next we changed one condition at a time. Swapping only the screen objective, the cell line, the treatment, the perturbation modality or the hit definition produces no detectable loss; every interval includes zero, and none survives correction for testing five conditions at once. The models respond to a new experiment as a whole and show no detectable response to the single conditions that define it, although for a scientist conditions such as the drug are what the experiment is about.

\subsection{With candidates fixed, the condition-specific part shrinks}

Part of the whole-description effect comes from output length. Asked for 100 genes, these small models return between 17 and 44 usable gene names on average, and a shorter list has fewer chances to contain hits. A new description can therefore lower the score simply by changing how many genes the model writes. To remove this effect, we gave the same models a fixed set of 100 candidates per target (72 target screens, 50 sources) and ranked them by how likely the model was to name each one. Under this design, the whole-description swap costs 0.003 [$-$0.001, 0.008] with each target's own candidate set and 0.008 [$-$0.001, 0.021] with a candidate set shared across models (Figure~\ref{fig:interventions}, bottom). In small open models, much of the effect of a new description thus comes from how many genes the model writes.

\section{Related Work}

AssayBench introduced the task and showed that ranking genes by how often they were hits in past screens is a strong baseline \citep{debrouwer2026assaybench}. We turn that observation into a measurement for each model and test it with direct edits. In single-cell perturbation prediction, Systema showed that much apparent accuracy reflects a response shared by most perturbations \citep{vinas2025systema}, and CORE showed that gene priors inflate aggregate metrics and proposed per-gene evaluation \citep{yuan2026plausibility}. Our swap test brings the same concern to ranking genes for a whole experiment: it asks how a model's output changes when the experiment changes.

\paragraph{Existing fixes, seen through the swap test.} Several recent methods try to make LLM predictions for experiments more accurate. They take three routes. All of them report one overall score, such as utility, accuracy or hit rate, so none can tell whether it raised the shared floor or the condition-specific part.

\emph{Adding knowledge.} PertMind trains a 4B model with reinforcement learning on drug-response data and uses it to write a screen-specific biology brief, which a frontier model reads alongside the screen description \citep{tang2026pertmind}. On the same 334 test screens we study, the brief raises AnDCG@100 for GPT-5.4, Gemini 3 Pro and Qwen3.5-397B, and a brief borrowed from another screen does not help. That control shows the brief is specific to its screen. It does not show that the final ranking is: a brief written for one screen can still steer the ranker toward well-known pathway genes that score well on every screen in its phenotype class. The swap gap would reveal this, because such a ranking would score as well on a donor screen.

\emph{Averaging measured responses.} MechPert asks several LLM runs which genes regulate an untested gene. It then predicts the effect of switching off that gene as a weighted average of the measured effects of the genes they name \citep{martell2026mechpert}. Averaging pulls each prediction toward the response that most perturbations share, which Systema found inflates accuracy \citep{vinas2025systema}.

\emph{Experimental feedback.} BioDiscoveryAgent proposes genes over rounds of a screen and updates on the measured results \citep{roohani2025biodiscoveryagent}; biology-in-the-loop trains a neural network on 1,349 past AssayBench screens to choose each next batch of genes \citep{edwards2026biologyloop}. In BioDiscoveryAgent, removing the task description barely changes the hit ratio after 30 rounds on one immune-cell screen (0.106 versus 0.108), so the feedback carries the condition-specific part. The first batch, chosen before any feedback, rests on the model's prior knowledge alone, and the swap gap applies there. More broadly, a high score earned without using the conditions is a form of shortcut learning \citep{geirhos2020shortcut,gururangan2018annotation} and resembles popularity biases in LLM gene prioritization \citep{neeley2025geneprioritization}.

\section{Discussion}

\paragraph{Sources of the floor.} Four explanations fit the data, and each makes a different prediction. First, genes that are hits in many screens, such as core essential genes, deserve to rank high everywhere; but the floor survives the removal of all survival and growth screens, so shared biology is not the whole story. Second, models may favor genes that are common in the literature, a popularity bias already reported for LLM gene prioritization \citep{neeley2025geneprioritization}; the fact that a fixed list matches a borrowed answer points this way. Third, models may lack the capacity to link a condition to its genes; the steady growth of the gap with scale supports this. Fourth, part of the response comes from the output format, as the fixed-candidate results show for small models. The tools in this paper can separate these explanations: a popularity bias predicts a fixed list dominated by heavily studied genes, a capacity limit predicts single-condition effects that appear at scale, and a format effect vanishes once the candidates are fixed. Three recommendations follow.

\textbf{Report the swap gap next to utility.} It needs no new experiments, because any benchmark with several screens per phenotype class can score each answer against a donor screen. A method that raises utility without changing the gap has improved general knowledge rather than its reading of the experiment.

\textbf{Test single conditions, not only whole descriptions.} A model that reacts to a new description may still ignore the drug, the cell line or the screen objective. Single-condition edits with paraphrase controls make this visible.

\textbf{Fix the candidate genes before explaining a score change.} A free-form list changes both in which genes it names and in how many. A fixed candidate set keeps only the first.

\paragraph{Next step.} Our edits use open models of up to 7B parameters. Running the same edits on frontier models will show whether larger models respond to single conditions.

\paragraph{Toward a fix.} Models already react when the whole experiment changes; the missing step is to make each single condition matter. A harness, a procedure wrapped around the model, could write versions of the screen description that each change one condition: reversing the screen objective from sensitivity to resistance, switching from turning genes off to turning them up, or replacing the drug with one that acts through a different mechanism. The model ranks the same genes under every version. Genes that stay on top in every version form the shared floor. Genes whose ranks move with the condition form the condition-specific part, and the harness keeps those whose ranks move the way the biology predicts, for example sensitizing genes that drop when the screen asks for resistance instead. Unlike screen-specific briefs \citep{tang2026pertmind}, which add knowledge, this asks the model to compare experiments directly, and the swap gap and single-condition edits test whether it works.

\bibliography{references}

@article{debrouwer2026assaybench,
  title={AssayBench: An Assay-Level Virtual Cell Benchmark for {LLMs} and Agents},
  author={De Brouwer, Edward and Edwards, Carl and Wu, Alexander and Collier, Jenna and Heimberg, Graham and Li, Xiner and Subramaniam, Meena and Hajiramezanali, Ehsan and Richmond, David and H{\"u}tter, Jan-Christian and Mostafavi, Sara and Scalia, Gabriele},
  journal={arXiv preprint arXiv:2605.10876},
  year={2026}
}

@inproceedings{wu2024reasoning,
  title={Reasoning or Reciting? Exploring the Capabilities and Limitations of Language Models Through Counterfactual Tasks},
  author={Wu, Zhaofeng and Qiu, Linlu and Ross, Alexis and Aky{\"u}rek, Ekin and Chen, Boyuan and Wang, Bailin and Kim, Najoung and Andreas, Jacob and Kim, Yoon},
  booktitle={Proceedings of the 2024 Conference of the North American Chapter of the Association for Computational Linguistics},
  year={2024}
}

@article{neeley2025geneprioritization,
  title={Survey and Improvement Strategies for Gene Prioritization with Large Language Models},
  author={Neeley, Matthew and Qi, Guantong and Wang, Guanchu and Tang, Ruixiang and Mao, Dongxue and Liu, Chaozhong and Pasupuleti, Sasidhar and Yuan, Bo and Xia, Fan and Liu, Pengfei and Liu, Zhandong and Hu, Xia},
  journal={arXiv preprint arXiv:2501.18794},
  year={2025}
}

@inproceedings{ribeiro2020checklist,
  title={Beyond Accuracy: Behavioral Testing of {NLP} Models with {CheckList}},
  author={Ribeiro, Marco Tulio and Wu, Tongshuang and Guestrin, Carlos and Singh, Sameer},
  booktitle={Proceedings of the 58th Annual Meeting of the Association for Computational Linguistics},
  pages={4902--4912},
  year={2020}
}

@article{vinas2025systema,
  title={Systema: A Framework for Evaluating Genetic Perturbation Response Prediction beyond Systematic Variation},
  author={Vi{\~n}as Torn{\'e}, Ramon and Wiatrak, Maciej and Piran, Zoe and Fan, Shuyang and Jiang, Liangze and Teichmann, Sarah A. and Nitzan, Mor and Brbi{\'c}, Maria},
  journal={Nature Biotechnology},
  year={2025}
}

@article{yuan2026plausibility,
  title={Plausibility Is Not Prediction: Contrastive Evidence for {LLM}-Based Cellular Perturbation Reasoning},
  author={Yuan, Xinyu and Liu, Xixian and Zhao, Jianan and Zhang, Yashi and Guo, Hongyu and Tang, Jian},
  journal={arXiv preprint arXiv:2606.01042},
  year={2026}
}

@article{tang2026pertmind,
  title={{PertMind}: Eliciting Emergent Biological Reasoning in {LLM} via Reinforcement Learning on Cellular Perturbation Data},
  author={Tang, Zhenchao and Xu, Xiaogang and Wu, Jiafei and Guan, Jiahui and Li, Bo and Lv, Tianxu and Zhou, Jiale and He, Haohuai and Song, Zhi and Huang, Hanbo and Huang, Jiehui and Lin, Xun and Deng, Zhipeng and Li, Zhaoxing and Chen, Guanxing and Li, Yaokun and Li, Mengran and Zhang, Songming and Liu, Zhe},
  journal={arXiv preprint arXiv:2608.16419},
  year={2026}
}

@article{martell2026mechpert,
  title={{MechPert}: Mechanistic Consensus as an Inductive Bias for Unseen Perturbation Prediction},
  author={Boubnovski Martell, Marc and Stoisser, Josefa Lia and Phillips, Lawrence and Misra, Aditya and Kitchen, Robert and Ferkinghoff-Borg, Jesper and Yu, Jialin and Torr, Philip and M{\"a}rten, Kaspar},
  journal={arXiv preprint arXiv:2602.13791},
  year={2026}
}

@inproceedings{roohani2025biodiscoveryagent,
  title={{BioDiscoveryAgent}: An {AI} Agent for Designing Genetic Perturbation Experiments},
  author={Roohani, Yusuf and Lee, Andrew and Huang, Qian and Vora, Jian and Steinhart, Zachary and Huang, Kexin and Marson, Alexander and Liang, Percy and Leskovec, Jure},
  booktitle={International Conference on Learning Representations},
  year={2025}
}

@article{edwards2026biologyloop,
  title={Biology-in-the-loop: Amortized Adaptive Hit Discovery in {CRISPR} Screens},
  author={Edwards, Carl and De Brouwer, Edward and Li, Xiner and Lee, Namkyeong and Hajiramezanali, Ehsan and Biton, Anne and Mostafavi, Sara and Scalia, Gabriele},
  journal={arXiv preprint arXiv:2609.11877},
  year={2026}
}

@article{geirhos2020shortcut,
  title={Shortcut Learning in Deep Neural Networks},
  author={Geirhos, Robert and Jacobsen, J{\"o}rn-Henrik and Michaelis, Claudio and Zemel, Richard and Brendel, Wieland and Bethge, Matthias and Wichmann, Felix A.},
  journal={Nature Machine Intelligence},
  volume={2},
  number={11},
  pages={665--673},
  year={2020}
}

@inproceedings{gururangan2018annotation,
  title={Annotation Artifacts in Natural Language Inference Data},
  author={Gururangan, Suchin and Swayamdipta, Swabha and Levy, Omer and Schwartz, Roy and Bowman, Samuel and Smith, Noah A.},
  booktitle={Proceedings of the 2018 Conference of the North American Chapter of the Association for Computational Linguistics},
  pages={107--112},
  year={2018}
}

\end{document}